\documentclass[times,twocolumn,final]{elsarticle}

\usepackage{amssymb}
\usepackage{amsmath}

\usepackage{lineno}
\usepackage{subfigure}
\usepackage{url}

\begin{document}

\begin{frontmatter}



\title{Diverse Style Transfer for Multiple Artists}


\author{Bin Liu\fnref{label1}} 
\ead{nyliubin@nchu.edu.cn}

\author{Wenhui Liu\fnref{label2}} 
\ead{liuwenhui2023@email.szu.edu.cn}

\author{Yubo Ma\fnref{label1}} 
\ead{2304081200005@stu.nchu.edu.cn}

\author{Zhi-Fen He\fnref{label1}} 
\ead{zfhe323@nchu.edu.cn}

\author{Bo Li\corref{cor1}\fnref{label1}} 
\cortext[cor1]{libo@nchu.edu.cn}



\affiliation[label1]{organization={School of Mathematics and Information Science, Nanchang Hangkong University},
            city={Nanchang},
            country={China}}

\affiliation[label2]{organization={College of Electronics and Information Engineering, Shenzhen University},
            city={Shenzhen},
            country={China}} 


\begin{abstract}
Recent advances in single-reference image stylization have demonstrated remarkable style transfer quality. However, although some studies have attempted to model an artist’s style from a collection of works, most existing methods still face two major limitations: the inability to handle multiple artistic domains (i.e., styles from different artists) and a lack of diversity in capturing the variations within an individual artist’s style. To address these issues, we introduce a novel unified framework that not only models the distinct style of each artist but also generates diverse stylizations per artist. Our approach comprises two key stages: style extraction and style generation. First, to tackle the multi-domain challenge, we extract discriminative style representations for each artist via supervised contrastive learning across different styles. Then, in the style generation phase, we employ a conditional denoising diffusion probabilistic model to learn the style distribution of each artist conditioned on their identity. This allows us to both build an accurate style model per artist and sample diverse outputs from within each artist’s style space. Quantitative and qualitative experiments validate the effectiveness of the proposed method.
\end{abstract}




\end{frontmatter}



\section{Introduction}
Style transfer is a widely studied image synthesis technique that aims to generate artistic images by incorporating the style of a given artist or artwork while preserving the structural content of a source image. Existing approaches can be broadly categorized into two categories: image-guided methods and domain-guided methods.

Image-guided style transfer methods aim at generating an artistic image with an arbitrary style image as reference. However, these methods  often lack diversity~\cite{zhang2018unreasonable} in their synthesized outputs. In addition, since an artist’s style encompasses high-level attributes, such as the use of color, brushstroke and light, these works struggle to fully and accurately capture the artist’s characteristic style from only a single arbitrary reference. For example, AdaIN~\cite{huang2017arbitrary} uses mean and variance to model the image style, AesFA~\cite{kwon2024aesfa} adopts the frequency to disentangle image style and MambaST~\cite{botti2025mamba} introduced a state space model for efficient style transfer. These strategies are insufficient for extracting the artist’s style.

\begin{figure*}
\centering
\includegraphics[width=.9\linewidth]{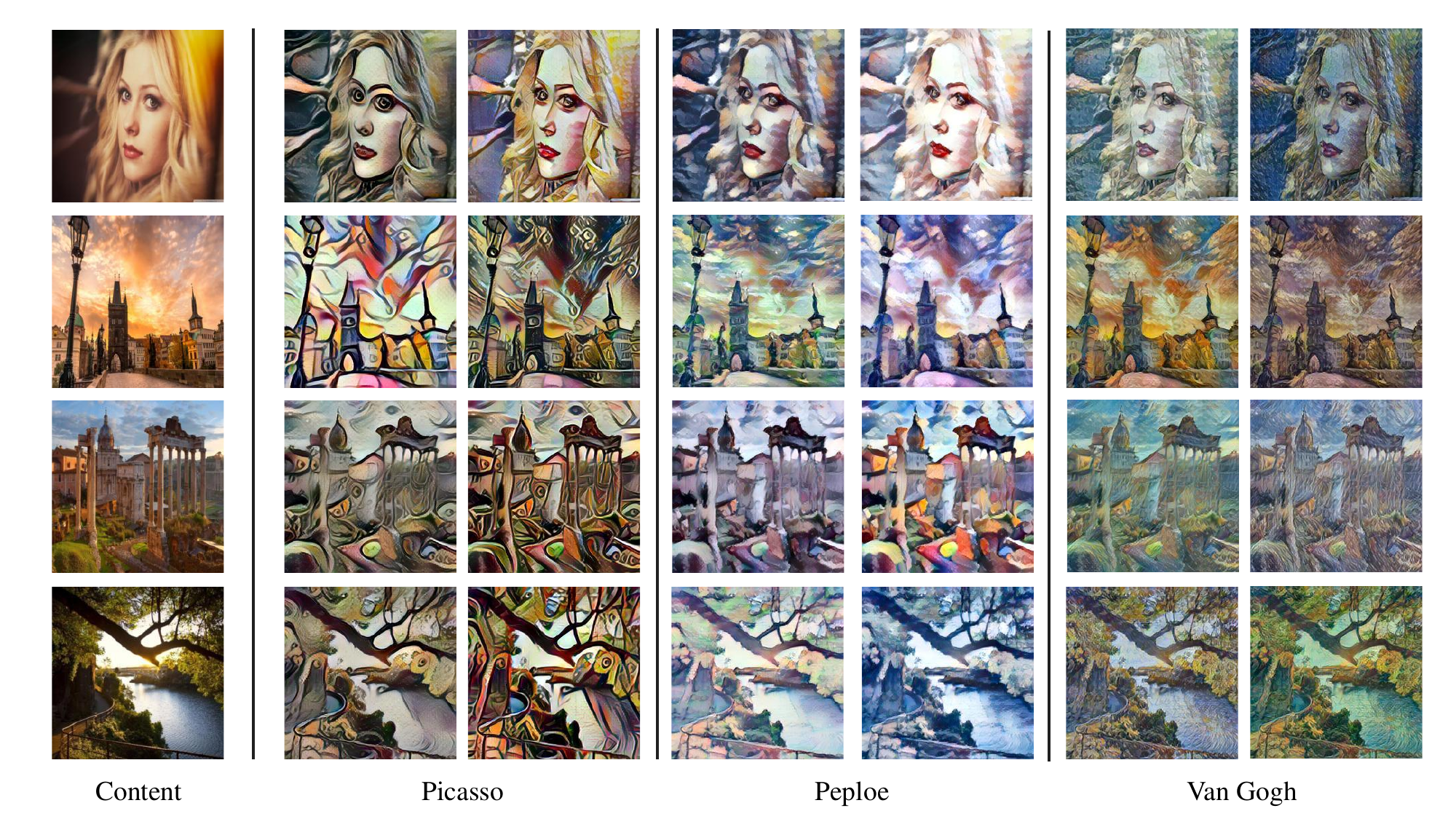}
\caption{
Given a content image and a name of artist, we can generate diverse style transfer results for each artist. We present a new framework to model multiple artists' styles through the proposed unified framework.}
\label{fig:cover}
\end{figure*}


In contrast to image-guided methods, domain-guided approaches define a collection of artworks by the same artist as a coherent domain and seek to capture the artist’s style by analyzing features across that domain. For example, AST~\cite{sanakoyeu2018style} proposed to learn the style genre of an artist from a collection of their artworks.  DIST~\cite{chen2021diverse} aligns the style distribution of an artist with a normal distribution. However, AST and DIST can only handle a single style domain, which means that it has to train multiple style models for different artists repeatedly. Although ASMA-GAN~\cite{chen2020anisotropic} and DRB-GAN~\cite{xu2021drb} extend AST~\cite{sanakoyeu2018style} to multi-domain through the incorporation of a domain label (i.e., artist's name), these methods suffer from lack of diversity. 

In this paper, we propose a novel style transfer method that simultaneously supports multiple artists and ensures diversity within each artist’s style. Our approach enables consistent multi-artist stylization within a unified model while allowing diverse and plausible output variations through random sampling in the latent space. As illustrated in Fig.~\ref{fig:cover}, given a content image, our model can synthesize images with different styles corresponding to different artists. Moreover, it captures the characteristic genre of each artist while offering diverse generation results. Additionally, the proposed framework bridges image-guided and domain-guided paradigms by accepting either an arbitrary style image or an artist’s identity as input. To effectively distinguish styles between artists, we employ supervised contrastive learning~\cite{khosla2020supervised} to enhance feature separability in the latent space. To address the challenge of diversity, we introduce a conditional denoising diffusion probabilistic model~\cite{ho2020denoising} that establishes a dual stochastic mapping between the style space and a Gaussian distribution. This allows us to generate diverse, meaningful style codes for each artist through random sampling of noise vectors and iterative denoising.

The main contributions of this work are three-fold:
\begin{itemize}
\item {We introduce a unified framework that bridges image-guided and domain-guided style transfer, capable of performing stylization using either an arbitrary reference image or an artist-level domain label.}
\item {We employ supervised contrastive learning to extract discriminative style representations for each artist, enhancing inter-artist separation in the latent space.}
\item {We adopt a conditional denoising diffusion probabilistic model to represent the style distribution of multiple artists, enabling diverse and controllable stylization through stochastic sampling.}
\end{itemize}

\section{Related Work}
Image style is very important for the analysis~\cite{chai2022artistic}, protection~\cite{GUO2026112105} and generation of digital assets~\cite{XIA2026112062}, and they have been under the attention of researchers all the time.
Unlike style transfer, a number of studies address image-to-image translation across two or more domains~\cite{yu2019multi, xue2025bibbdm,GAO2025111344}. Although these methods also learn the mapping between different image domains, they tend to focus on domain transfer between content-similar objects, such as summer to winter~\cite{yu2019multi}, sketch to photo~\cite{xue2025bibbdm} and oil paintings to ink-wash paintings~\cite{GAO2025111344}. They are not designed or suited for style transfer when the content and style image can be totally different. In this paper, we only introduce some methods highly related to ours since there are a large amount of research work in this field. 

\subsection{Image-Guided Style Transfer}
Image-guided style transfer aims to transfer the style of an artwork onto a given content image to create novel artistic images. Gatys \textit{et al.}~\cite{gatys2016image} first proposed to extract arbitrary images' contents and styles from a pretrained VGG-19 network~\cite{simonyan2014very}, and recombine the content of a photograph with the style of an artwork to perform stylization. 
AdaIN~\cite{huang2017arbitrary} adjusted the mean and variance of the photograph to match those of the artwork through a novel adaptive instance normalization layer. ArtFlow~\cite{an2021artflow} proposed to prevent content leak through reversible normalizing flows. AdaConv~\cite{chandran2021adaptive} proposed adaptive convolutions for structure-aware style manipulation. Chen \textit{et al.}~\cite{chen2021artistic} proposed a novel internal-external style transfer method with contrastive loss to learn the stylization-to-stylization relations. Kim \textit{et al.}~\cite{KIM2024109988} designed a controllable style transfer framework based on implicit neural representation. 
DualAST~\cite{chen2021dualast} proposed to learn simultaneously both the holistic artist-style from a collection of artworks and the specific artwork-style from a single style image. StyleID~\cite{chung2024style} introduced a novel artistic style transfer method based on a pre-trained large-scale diffusion model without any optimization. AesFA~\cite{kwon2024aesfa} proposed to decompose the image via its frequencies to better disentangle aesthetic styles from the reference image. MambaST~\cite{botti2025mamba} introduced a state space model for efficient style transfer. Recently, Liang \textit{et al.}~\cite{LIANG2026112422} introduce a generalizable 4D style transfer method with Gaussian Splatting. However, these methods suffer from lack of diversity.

To generate diverse stylization results, some enhanced image-guided style transfer methods have been proposed~\cite{li2017diversified, ulyanov2017improved, wang2020diversified}. Li \textit{et al.}~\cite{li2017diversified} and Ulyanov \textit{et al.}~\cite{ulyanov2017improved} proposed to maximize the distance among stylized images. DFP~\cite{wang2020diversified} perturbed the image feature maps with an orthogonal noise matrix while keeping the original style information unchanged. However, these approaches are designed to produce variations derived from a single artwork. In contrast, our work targets diversity at the artist level, capturing the broader and richer stylistic variations inherent across an artist’s entire body of work.

\subsection{Domain-Guided Style Transfer}
Domain-guided style transfer methods consider a collection of artworks belonging to the same artist as a domain, and aim to learn the artist's style genre from his artworks. Most existing domain-guided style transfer methods focus on either multi-domain capability~\cite{chen2018gated, chen2020anisotropic, xu2021drb} or diversity~\cite{chen2021diverse}. In contrast, we propose a novel unified framework that addresses both aspects simultaneously, enabling multi-artist style modeling within a single network while supporting diverse stylization outputs.

AST~\cite{sanakoyeu2018style} proposed to learn the style genre of an artist from a collection of their artworks. Kotovenko \textit{et al.}~\cite{kotovenko2019content} introduced a novel content transformation block designed as a dedicated part of the network to alter an object in a content and style-specific manner. TPFR~\cite{svoboda2020two} performed stylization conditioning on a set of examples describing the desired style. Following AST~\cite{sanakoyeu2018style}, some improved style transfer methods~\cite{chen2020anisotropic, xu2021drb} are proposed to handle multiple domains within a single model. ASMA-GAN~\cite{chen2020anisotropic} extended AST~\cite{sanakoyeu2018style} to multi-domain through the incorporation of a domain label (i.e., artist's name). Given a content image, ASMA-GAN can produce multiple stylization results with different style genres (domains). Although ASMA-GAN can handle multiple styles in a single model, it can only accept the domain label as reference, and cannot simultaneously support image-guided stylization for more fine-grained guidance, reducing the flexibility of control. To shrink the gap between image-guided and domain-guided style transfer, DRB-GAN~\cite{xu2021drb} models style codes to connect the style encoding network and the style transfer network. Despite of the improvements on multi-domain capability, the above methods assume deterministic stylization with the input of a specific domain label. To address style diversity, DIST~\cite{chen2021diverse} aligns the style distribution of an artist with a normal distribution through an invertible cross-space mapping, but it is limited to handling only one artist at the same time.

\begin{figure*}[!t]
\centering
\includegraphics[width=.9\linewidth]{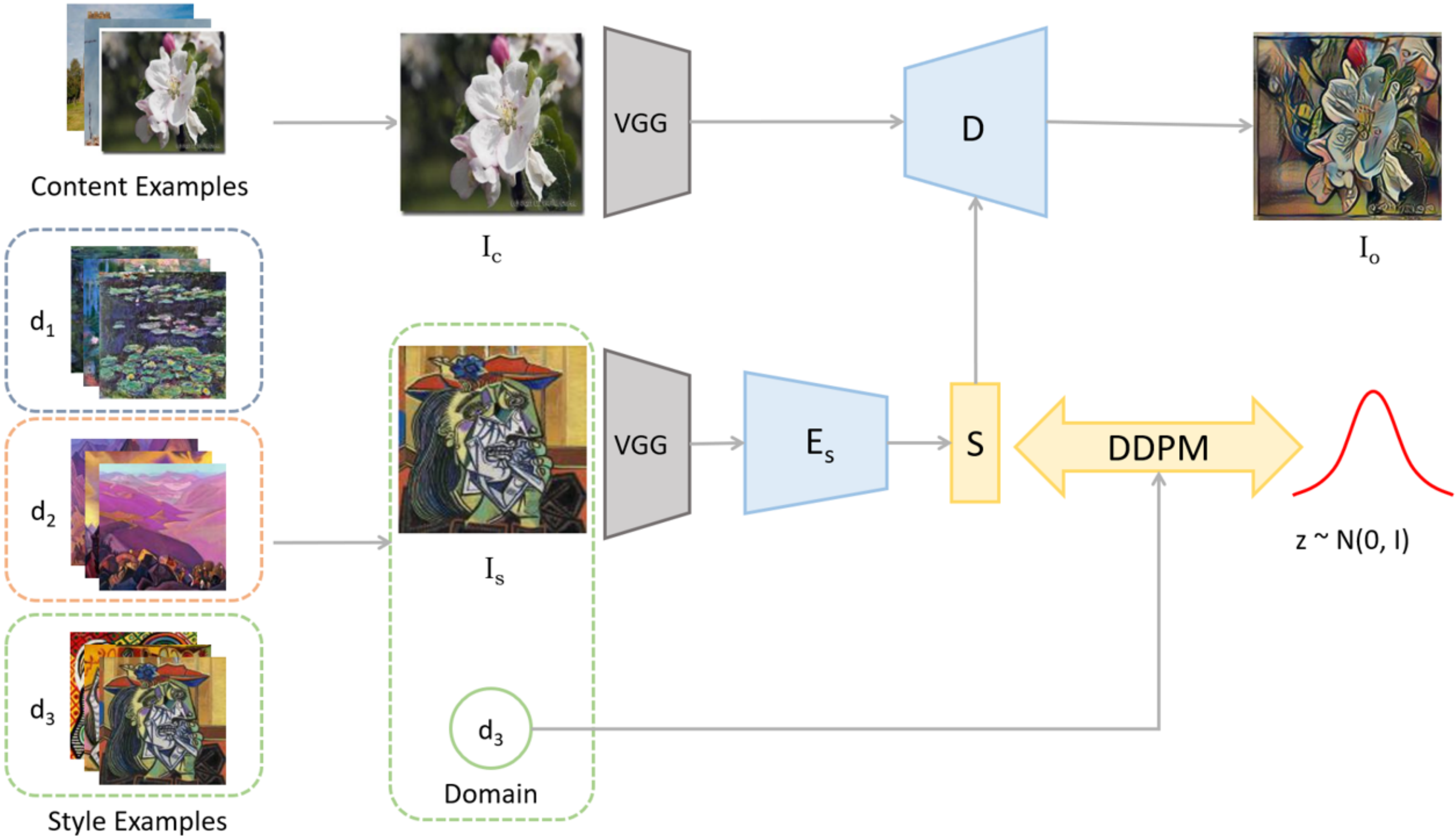}
\caption{
Illustration of the proposed unified framework. Our model supports both image-guided stylization from an arbitrary style image through $\mathbf{E}_s$ and diverse domain-guided stylization generation through sampling from the latent space of the DDPM. }
\label{fig:model}
\end{figure*}

\subsection{Diffusion Models}
Diffusion models (DMs) have gained growing recognition for their ability to produce high-quality images~\cite{ho2020denoising, dhariwal2021diffusion}. 
Among the increased research investment of DMs, neural style transfer has evolved by leveraging the generative capability of pre-trained DMs. For instance, InST~\cite{zhang2023inversion} introduced a textual inversion-based approach to map a given style into corresponding textual embeddings. To disentangle style and content, StyleDiffusion~\cite{wang2023stylediffusion} introduced a CLIP-based style disentanglement loss for fine-tuning DMs. 
To reduce the training cost of DMs, StyleID~\cite{chung2024style} proposed a novel algorithm that harmoniously merges style and content features within the self-attention layers of Stable Diffusion without any optimization process. The aforementioned methods require a style image as reference to guide the denoising process of DMs. To enable the synthesis of images with greater freedom, several approaches utilize text input as style condition. ZeCon~\cite{yang2023zero} introduced a patch-wise contrastive loss between generated samples and original image embeddings in the pre-trained diffusion model to achieve zero-shot stylization. ArtBank~\cite{zhang2024artbank} collected multiple collections of artworks categorized by various artists, and introduced an implicit style prompt bank to learn and store knowledge from each collection. Although ArtBank~\cite{zhang2024artbank} can stylize images with a name of artist as condition, it necessitates the training of multiple models for different artists. Inspired by these advancements, we propose a DM-based style generation module to model the style representations of different artists, which enables us to achieve multi-domain and diverse stylization.

\section{Methods}
\label{sec:methods}
Our goal is to learn a unified style transfer model that can generate stylized images of multiple artists, while capable of producing diverse stylized images for each artist. To achieve this, we adopt a two-stage architecture consisting of style extraction and style generation. As shown in  Fig.~\ref{fig:model}, in the style extraction stage, we train the style encoder $\mathbf{E}_s$ and the adaptive decoder $\mathbf{D}$ to extract artist-specific style codes. Then in the style generation stage, we train the conditional denoising diffusion probabilistic model (DDPM) module to build dual stochastic processes between the style codes extracted from the pre-trained $\mathbf{E}_s$ and the latent normal distribution. By integrating both stages, the proposed model supports both reference-based stylization from an arbitrary style image and diverse generation conditioned solely on artist identity through sampling from the latent space of the DDPM. 

\begin{figure*}[!h]
\centering
\includegraphics[width=.8\linewidth]{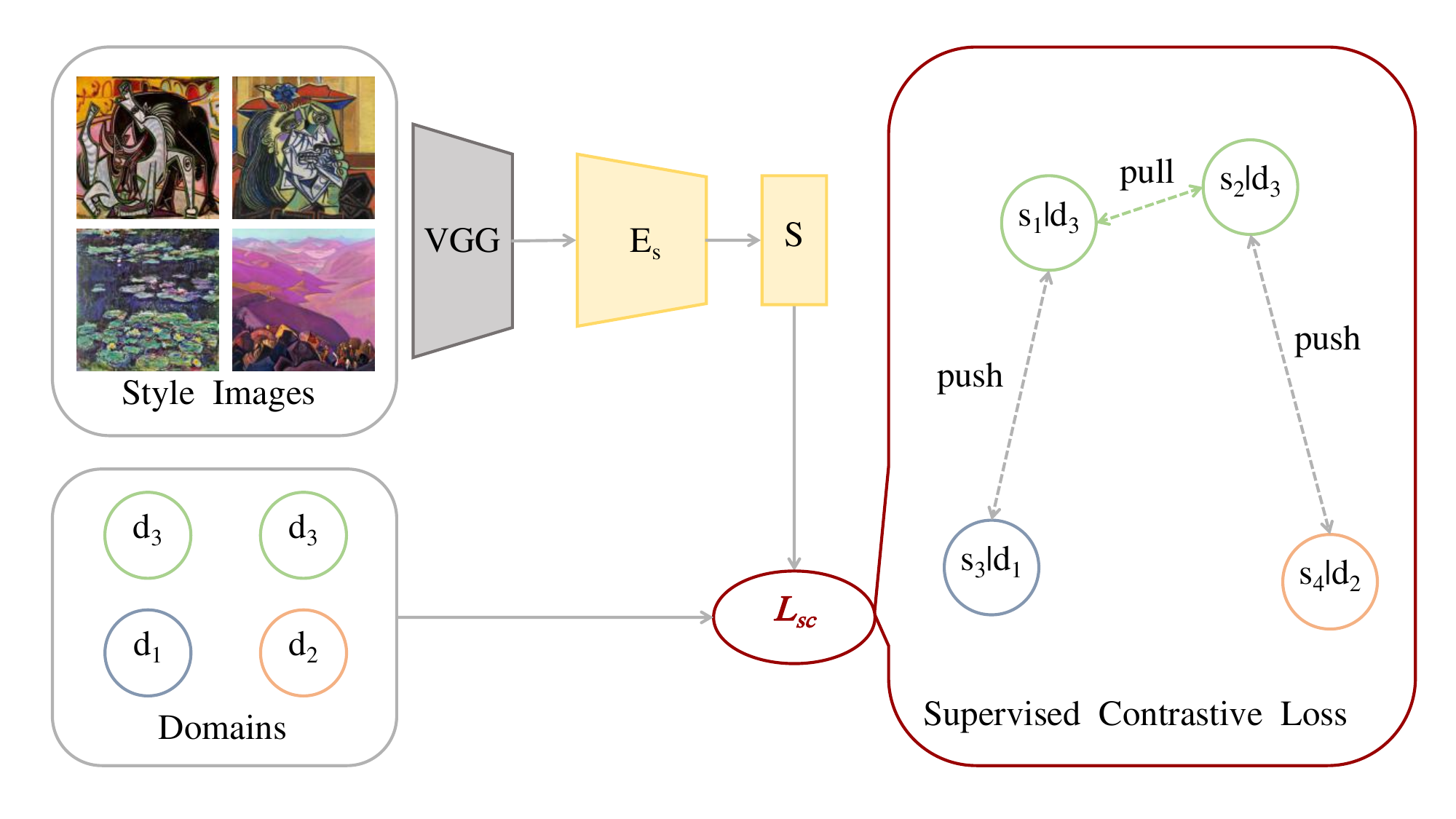}
\caption{
Illustration of the supervised contrastive loss ${L}_{sc}$. The inputs are style codes extracted from different style images and their corresponding domain labels. Specifically, $s_1$ and $s_2$ are style codes extracted from domain $d_3$, while $s_3$ and $s_4$ belong to domains $d_1$ and $d_2$ respectively. $s_1$ is pulled closer to $s_2$ and pushed away from $s_3$. With the guidance of ${L}_{sc}$, $\mathbf{E}_s$ is enforced to reduce the intra-domain distances and enlarge the inter-domain ones in the style space. 
}
\label{fig:contrastive}
\end{figure*}

\subsection{Style Extraction}
During the style extraction stage, the content image $\mathbf{I}_c$ and style image  $\mathbf{I}_s$ are first encoded into latent features using a pretrained VGG-19 network. Then the latent features of $\mathbf{I}_s$ are further encoded by a style encoder $\mathbf{E}_s$ to obtain the style codes, which are ingested into the decoder $\mathbf{D}$ to generate the corresponding stylization results based on the adaptive convolution operation~\cite{chandran2021adaptive}. Specially, we utilize supervised contrastive learning~\cite{khosla2020supervised} to extract discriminative style codes for each artist. Namely, we leverage label information to pull together the latent codes belonging the same artist in the style space, while simultaneously pushing apart samples from different artists. 

Given an artwork from a specified artist as a query sample, we select  $M$ artworks by the same artist as positive samples and $N$ artworks from other artists as negative samples. The style encoder $\mathbf{E}_s$ is then used to extract style codes from the query, positive, and negative samples, denoted as $s$, $s_i^+$ ($i = 1, \dots, M$) and $s_j^-$ ($j = 1, \dots, N$), respectively. These embeddings are subsequently used to compute the supervised contrastive loss ${L}_{sc}$, which is defined by 
\begin{equation}
\label{contrastive_loss}
L_{sc} = - \sum_{i=1}^{M} \log \frac {\exp(s \cdot s_i^+ / \tau)} {\sum_{i=1}^M \exp(s \cdot s_i^+ / \tau) + \sum_{j=1}^N \exp(s \cdot s_j^- / \tau)}
\end{equation}
where $\tau$ is the temperature to control the strength of penalties on the hard negative samples. 
Guided by ${L}_{sc}$, $s$ is encouraged to be closer to $s_i^+$ while be pushed away from $s_j^-$.
Therefore, ${L}_{sc}$ enhances inter-artist discriminability and intra-artist consistency in the style representation space, which is illustrated in Fig.~\ref{fig:contrastive}.

In addition to the supervised contrastive loss ${L}_{sc}$, we further employ a pretrained VGG-19 network $\phi$ to compute both content loss ${L}_c$ and style loss ${L}_s$. Specifically, the perceptual loss is adopted as ${L}_c$ to maintain structural consistency between the content image $\mathbf{I}_c$ and stylized output $\mathbf{I}_o$. ${L}_c$ is 
\begin{equation}
\label{content_loss}
L_c = ||\phi_{relu4\_1}(\mathbf{I}_o) - \phi_{relu4\_1}(\mathbf{I}_c)||_2,
\end{equation}
where $\phi_{relu4\_1}$ is the output of the $relu4\_1$ layer of VGG-19 for a given image, which is a later layer that is better related to semantics. 

As for style loss ${L}_s$, we match the style statistics of features, i.e., mean ($\mu$) and standard deviation ($\sigma$), extracted from style image $\mathbf{I}_s$ and output $\mathbf{I}_o$. We extract $K=4$ layers multi-scale features, where $\phi_k$ $(k=1, 2, 3, 4)$ refer to the $relu1\_1$, $relu2\_1$, $relu3\_1$ and $relu4\_1$ layers in our experiments.
\begin{equation}
\label{style_loss}
L_s = \sum_{k=1}^{K}||\mu(\phi_k(\mathbf{I}_o)) - \mu(\phi_k(\mathbf{I}_s))||_2 + ||\sigma(\phi_k(\mathbf{I}_o)) - \sigma(\phi_k(\mathbf{I}_s))||_2
\end{equation}

During this stage, the style encoder $\mathbf{E}_s$ and the adaptive decoder $\mathbf{D}$ are jointly  optimized to minimize the weighted sum of ${L}_{sc}$, ${L}_c$ and ${L}_s$.
\begin{equation}
\label{total_loss}
L = \lambda_{sc} L_{sc} + \lambda_c L_c + \lambda_s L_s
\end{equation}

\begin{figure}[!h]
\centering
\includegraphics[width=\linewidth]{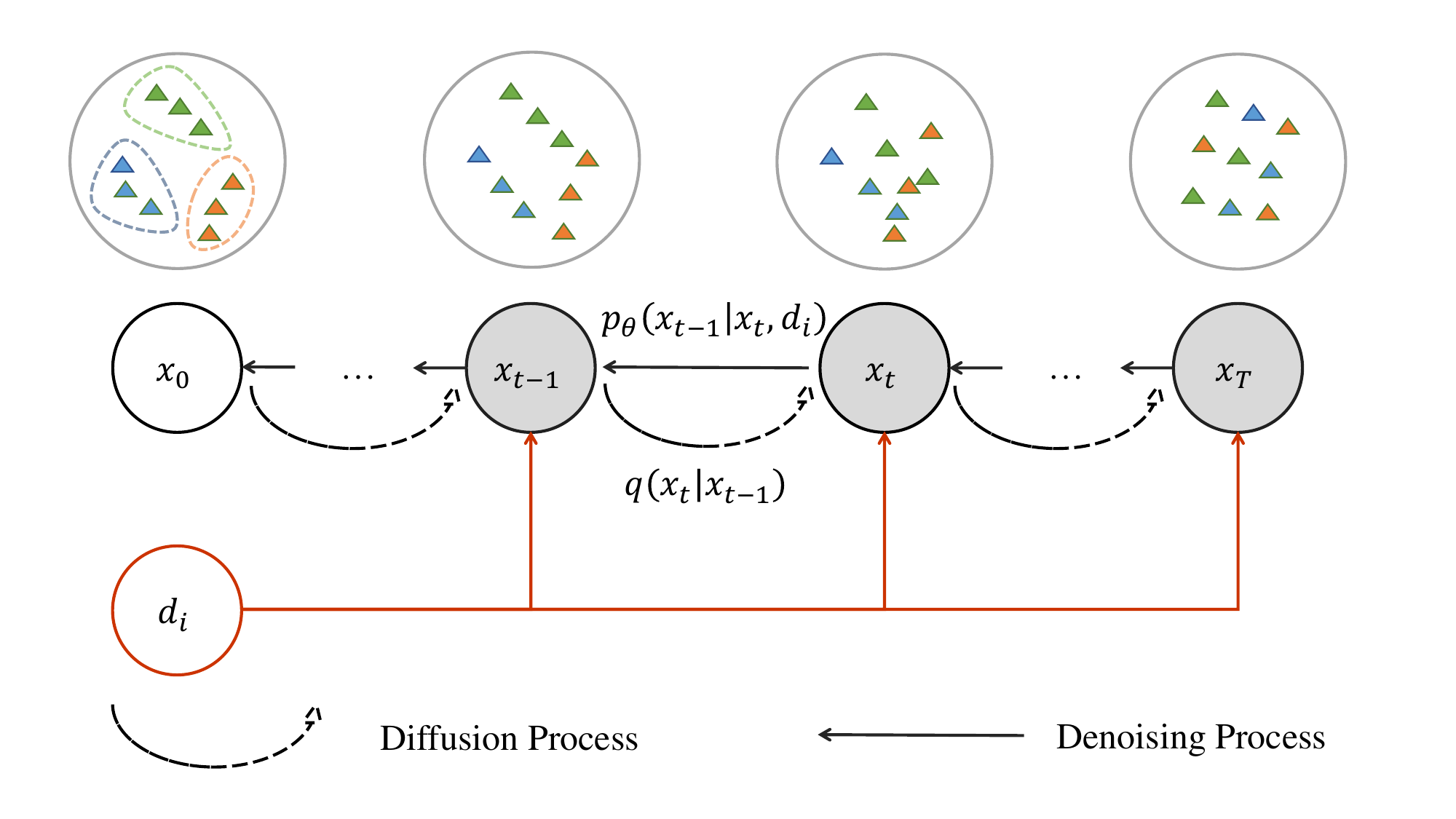}
\caption{
Illustration of the conditional DDPM module. Conditioned on the domain label, we build dual stochastic processes between style codes and Gaussian prior. Through the denoising process of conditional DDPM, we can produce diverse style codes by sampling the latent vector $x_T$ and the domain label $d_i$ randomly. 
}
\label{fig:ddpm}
\end{figure}

\subsection{Style Generation}
In the style generation stage, in order to accomplish domain-guided and diverse stylization, we propose to build dual stochastic processes between the artist-specific style space and the latent normal distribution through conditional DDPM. Specifically, given a style code $s$ sampled from domain $d$, we can transform the code to a Gaussian noise $z$ through the diffusion process of DDPM. Inversely, conditioned on domain label $d$, we can generate a new style code $s$ from Gaussian noise $z$ through the denoising process of DDPM. In a word, through the designed style modeling strategy, one can accomplish domain-guided stylization just with the domain label (artist's name), and can also generate diverse stylization results by sampling from the artist-specific latent space.

The detail of conditional DDPM module is illustrated in Fig.~\ref{fig:ddpm}. Here, $x_0 = s$ is a sample of style codes and $x_T = z$ is a noise from normal distribution, while $d_i$ is the corresponding domain label of style code $s$. The diffusion process of conditional DDPM perturbs the style code $x_0$ to latent variable $x_T$ of normal distribution by gradually adding Gaussian noises, which is the same with traditional DDPM:
\begin{equation}
\label{cddpm}
q(x_1, x_2, ..., x_T|x_0) = \prod_{t=1}^T{q(x_t|x_{t-1})}
\end{equation}
where $q(x_t|x_{t-1})= N(x_t;\sqrt{1-\beta_t} x_{t-1},\beta_t I)$, $\beta_t$ is a small positive constant, $t$ is the index of transition steps, and $T$ is the maximum transition step. The whole process gradually perturbs original data $x_0$ to Gaussian noise $x_T$. According to the Kolmogorov equation, the sampling distribution of $x_t$ can be directly derived from $x_0$:
\begin{equation}
\label{ddpm1}
q(x_t|x_0) = N(x_t;\sqrt{\overline{\alpha_t}} x_0, (1-\overline{\alpha_t}) I)
\end{equation}
where $\alpha_t=1-\beta_t$ and $\overline{\alpha_t}=\prod_{s=1}^t \alpha_s$.

The denoising process of conditional DDPM predicts style code $x_0$ from latent variable $x_T \sim N(0, I)$ with the domain label $d_i$ as condition:
\begin{equation}
\label{cddpm1}
p_\theta(x_0, x_1, ..., x_{T-1}|x_T,d_i) = \prod_{t=1}^T{p_\theta(x_{t-1}|x_t,d_i)}
\end{equation}
where $p_\theta(x_{t-1}|x_t,d_i)=N(x_{t-1}; \mu_\theta(x_t,t,d_i), \sigma_\theta (t)^2 I)$. The parameterization of $\mu_\theta$ and $\sigma_\theta$ are defined by,
\begin{equation}
\label{cddpm2}
\mu_\theta(x_t, t, d_i) = \frac{1}{\sqrt{\alpha_t}}(x_t-\frac{\beta_t}{\sqrt{1-\overline{\alpha_t}}}\epsilon_\theta(x_t,t,d_i)), \; \sigma_\theta(t) = \beta_t^{-\frac{1}{2}}
\end{equation}
where $\epsilon_\theta$ is a neural network that aims to predict the noise $\epsilon$ added in the diffusion process.
Through a series of derivation, we get the simplified training objective of conditional DDPM:
\begin{equation}
\label{cddpm3}
L_{ddpm}=E_{\epsilon, x_0, t, d_i}[||\epsilon-\epsilon_\theta(\sqrt{\overline{\alpha_t}} x_0 + \sqrt{1-\overline{\alpha_t}} \epsilon, t, d_i)||^2]
\end{equation}
Note that we incorporate the domain label $d_i$ as the input of $\epsilon_\theta$, which controls the style of generated code.

\begin{figure*}[!t]
\centering
\includegraphics[width=\linewidth]{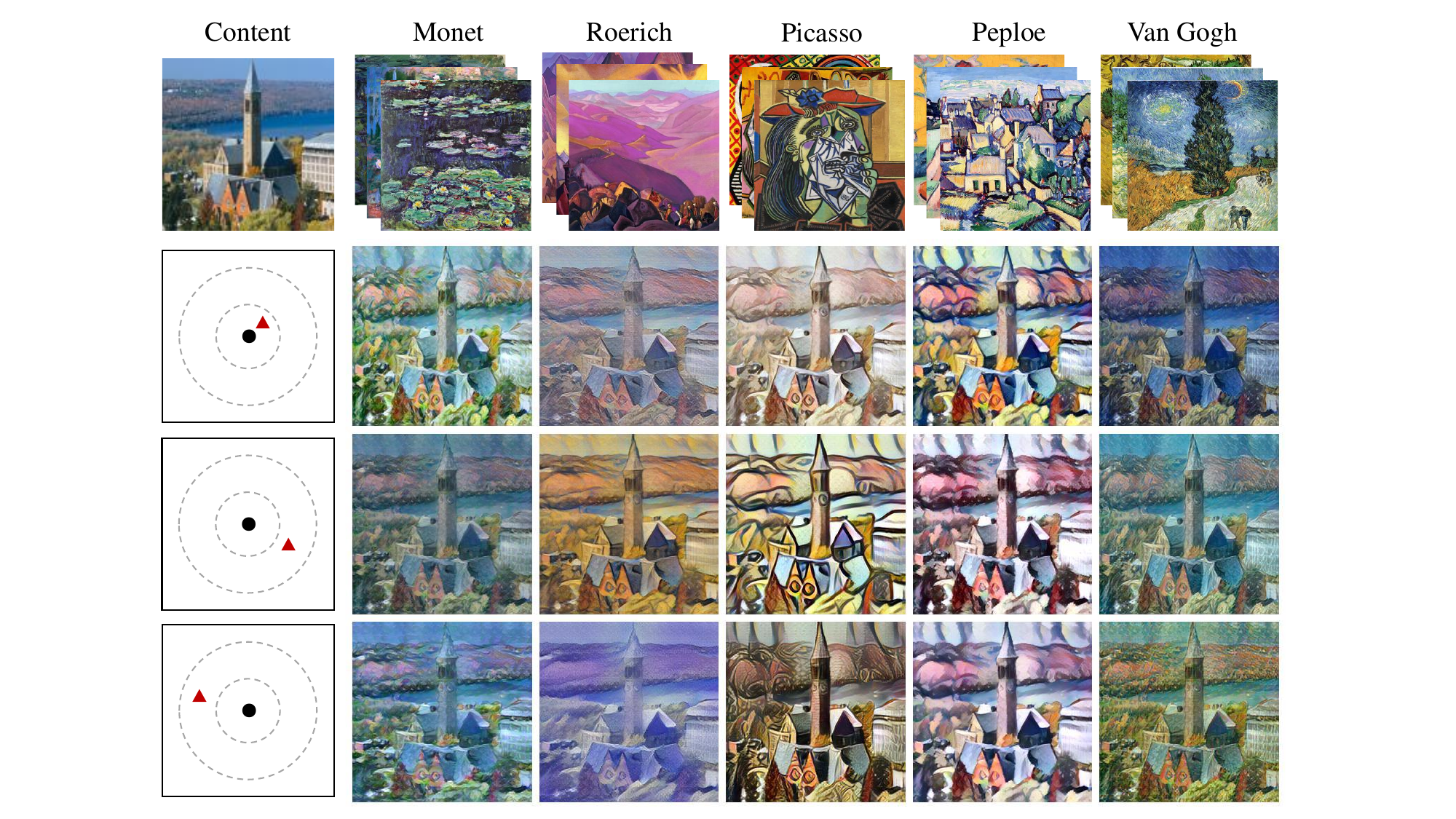}
\caption{
Different stylized results for the same content image. Given the name of an artist as the domain label, we can produce diverse and reasonable stylization results for the artist by random sampling from the latent normal distribution.
}
\label{fig:analysis}
\end{figure*}

\begin{figure*}[!t]
\centering
\includegraphics[width=\linewidth]{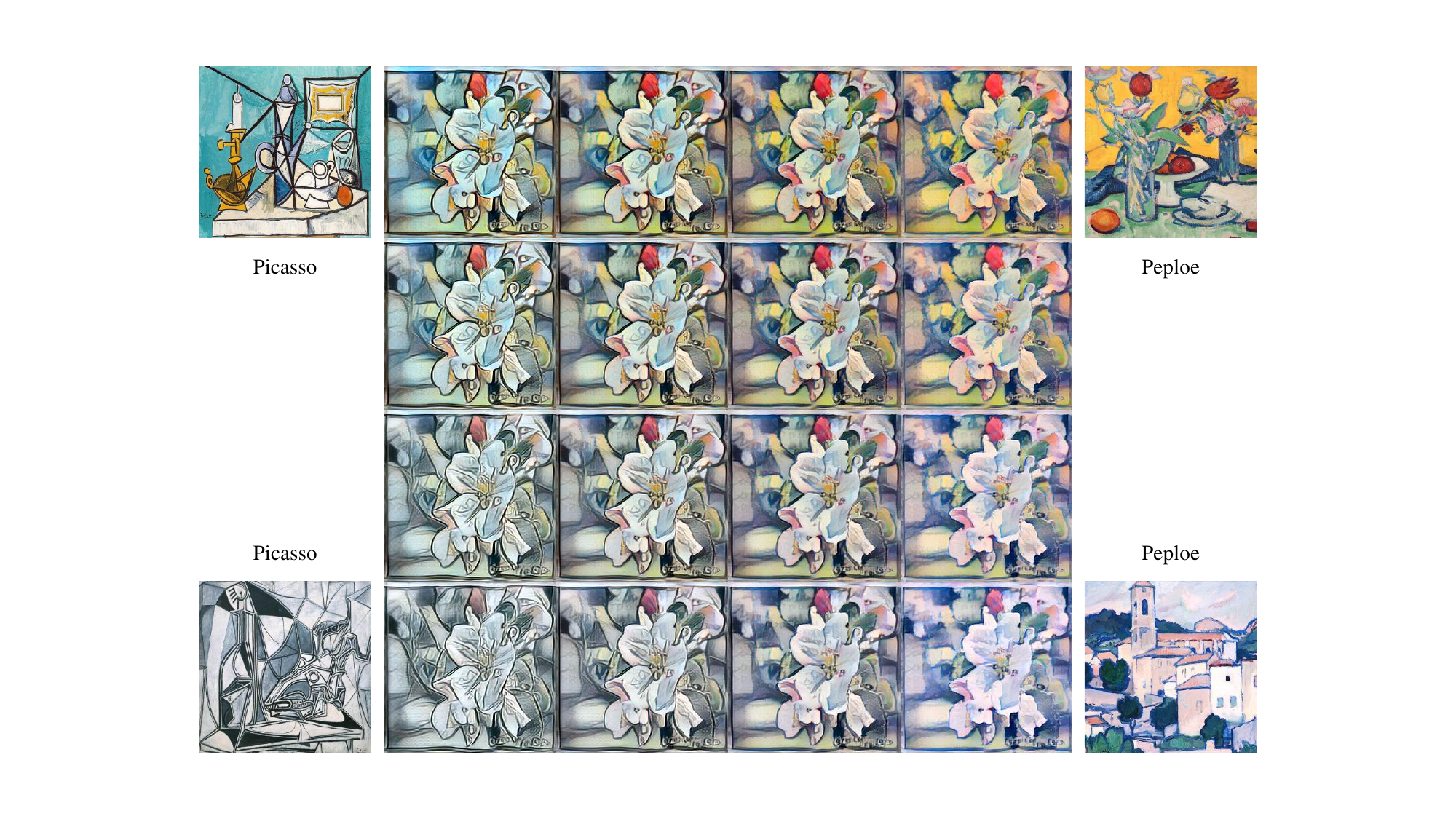}
\caption{
Linear interpolation results of multiple styles. The input style images are shown in the four corners.
}
\label{fig:interpolation}
\end{figure*}

\subsection{Implementation details}
Our style encoder $\mathbf{E}_s$ and adaptive decoder $\mathbf{D}$ follow the architectural design of AdaConv~\cite{chandran2021adaptive}, an effective framework for artistic style transfer. The pretrained VGG-19 network encodes the input content and style images, each of size $256\times256\times3$, into latent features of dimension $32\times32\times512$ at the $relu4\_1$ layer. The style feature is then processed by $\mathbf{E}_s$ to produce a style code $s$ with 512 dimensions. This code is passed to kernel predictors that generate weights for the depth-wise convolutional layers in $\mathbf{D}$, enabling the transformation of content features into a stylized output. To compute the supervised contrastive loss ${L}_{sc}$, the style code sis normalized onto the unit hypersphere, allowing similarity measurement via inner products. The loss weighting coefficients in Eq.~\ref{total_loss} are set as $\lambda_c  = 1$, $\lambda_s  = 10$, $\lambda_{sc}  = 5$.

The noise predicting network $\epsilon_\theta$ within the conditional DDPM module is structured as a time-conditioned U-Net which outputs a 512-dimensional vector. The domain labels $d$ guide the denoising process by modulating the feature layers of $\epsilon_\theta$ throughout each denoising step.

We use the Adam optimizer with an initial learning rate of 1e-4. Other parameters are set to default values. We train $\mathbf{E}_s$ and $\mathbf{D}$ for 20K iterations with a batch size of 16, then DDPM is trained for 20K iterations with a batch size of 64. The whole model is trained on an Nvidia 4090 GPU for about 5 hours.

\section{Experiments}
In this section, we conduct experiments to evaluate the performance of the proposed method. We first present visualizations of stylization results generated by our model and provide qualitative comparisons with state-of-the-art approaches. Subsequently, quantitative evaluations are carried out to objectively measure its effectiveness. Finally, ablation studies are performed to demonstrate the contribution of the supervised contrastive loss in our framework.

\subsection{Datasets}
The training data is composed of the content images sampled from MS-COCO dataset~\cite{lin2014microsoft} and style images collected from WikiArt dataset~\cite{karayev2013recognizing}. Besides, we refer to the painter of the style images as the domain label. In the training stage, we randomly sample image patches of size 256$\times$256 from the content and style datasets. In the inference stage, style images need to be resized to 256$\times$256 resolution while content images can be of any size. 

\subsection{Baselines} 
In this section, we evaluate the performance of the proposed method against several state-of-the-art approaches: AdaIN~\cite{huang2017arbitrary}, ArtFlow~\cite{an2021artflow}, StyleID~\cite{chung2024style}, AesFA~\cite{kwon2024aesfa}, MambaST~\cite{botti2025mamba}, AST~\cite{sanakoyeu2018style}, and ASMA-GAN~\cite{chen2020anisotropic}. Among these baselines, AdaIN, ArtFlow, StyleID, AesFA and MambaST are image-guided methods that require a reference style image to extract the target style. AST is capable of learning the style of a specific artist from a collection of artworks, while ASMA-GAN extends this capability to multiple artists within a single model.
In contrast to these methods, our approach simultaneously addresses multi-domain and diverse style transfer. It allows the synthesis of diverse stylization results for various artists within a unified model using only a domain label as input. Furthermore, our method bridges the gap between image-guided and domain-guided paradigms by supporting both arbitrary reference images and artist domain labels for flexible and controllable style transfer. All the baselines are trained using publicly available implementations with default configurations. 

\begin{figure*}[!t]
\centering
\includegraphics[width=0.92\textwidth]{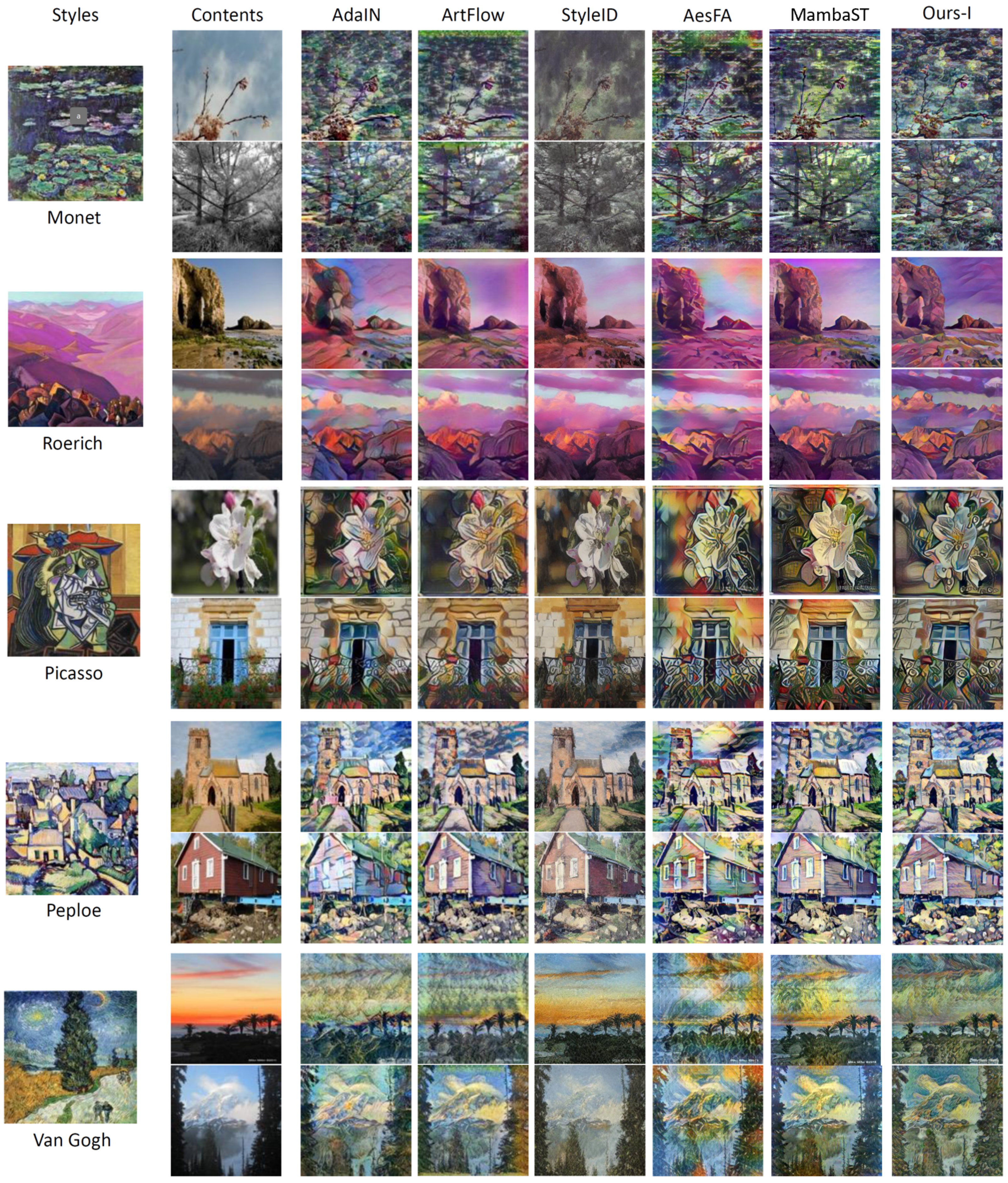}
\caption{
Qualitative comparisons of different image-guided methods. The first two columns show different style images and content images. The middle five columns show the stylization results generated by different image-guided methods, while the last column presents results generated by our image-guided branch.
}
\label{fig:comparison_i}
\end{figure*}

\subsection{Qualitative Evaluation}\label{sec: Qualitative Evaluation}
\subsubsection{Diverse Style Transfer for Multiple Artists}
In Fig.~\ref{fig:analysis}, we demonstrate the diverse stylization results of multiple artists generated from our domain-guided branch. Specifically, we sample different noise vectors from a normal distribution and generate multiple style codes through DDPM module with the domain label as condition. Then the style codes combined with features of content images are fed into the adaptive decoder $\mathbf{D}$ to generate diverse stylized images.
As shown in Fig.~\ref{fig:analysis},  We can see that our model can produce significantly diverse artistic images with remarkable visual genre for each artist.

\subsubsection{Style Interpolation}
To validate the smoothness of our latent style space, we demonstrate the style interpolation of different style images in the style space. Fig.~\ref{fig:interpolation} demonstrates interpolation results between multiple styles defined using reference images shown in the four corners. We obtain satisfactory intra-domain (vertically) and inter-domain (horizontally) interpolation results.

\begin{figure*}[!t]
\centering
\includegraphics[width=0.8\linewidth]{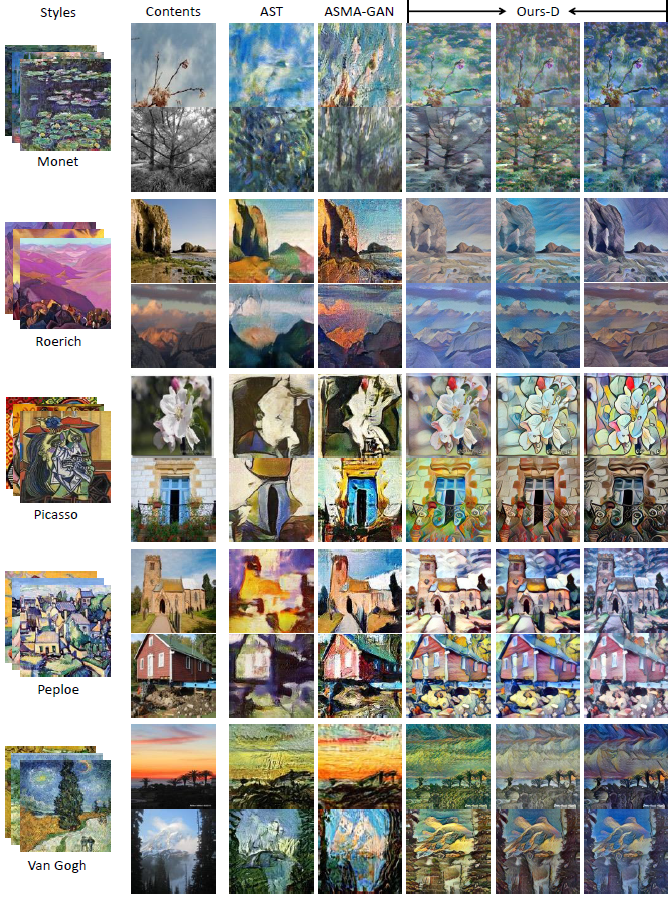}
\caption{
Qualitative comparisons of different domain-guided methods. The first two columns show different image domains and content images. The middle two columns show the stylization results generated by different domain-guided methods, while the last three columns are diversified results generated by our domain-guided branch. 
}
\label{fig:comparison_d}
\end{figure*}

\subsubsection{Qualitative Comparison}
In Fig.~\ref{fig:comparison_i}, we compare the stylization results of our method with other image-guided baselines. Note that \textit{Ours-I} represents stylization through the image-guided branch. We select 5 artworks from different artists as style images, and two content images are stylized with the guidance of each style image. AdaIN~\cite{huang2017arbitrary} sometimes fails to preserve fine-grained details (e.g., the door of the house is not distinguishable in row 8). Artflow~\cite{an2021artflow} usually generates undesired artifacts at the edges of images (e.g., rows 1 and 2). StyleID~\cite{chung2024style} appears to preserve more structures than above methods. However, it sometimes loses the color information of style image (e.g., rows 1 and 2). AesFA~\cite{kwon2024aesfa} and MambaST~\cite{botti2025mamba} seem to generate more vivid results, but the color and the structure of AesFA are misaligned (e.g., rows 9 and 10) and Mamba ST lacks some style, such as the flower in row 5. 
In comparison, the stylized images by the proposed method contain less artifacts, and preserve more structural details of the content images while equipped with the characteristics of the style image.

In Fig.~\ref{fig:comparison_d}, we demonstrate the visual results of our method against other domain-guided baselines. Note that \textit{Ours-D} represents stylization through the domain-guided branch. We select 5 artists as domain labels, and two content images are stylized with the guidance of each label. Note that for domain-guided style transfer, we do not require any style image as reference to extract the target style. In the resolution of 256$\times$256, AST~\cite{sanakoyeu2018style} fails to preserve the main structures of content images. Although ASMA-GAN~\cite{chen2020anisotropic} is able to preserve more structures than AST~\cite{sanakoyeu2018style}, it still fails to preserve fine-grained details. Furthermore, given a content image, both AST~\cite{sanakoyeu2018style} and ASMA-GAN~\cite{chen2020anisotropic} can only generate a single result for each artist. In contrast, given a content image and a domain label, the proposed method can generate diverse results by 
random sampling in the normal distribution. Compared with other methods , stylization results generated by the proposed method can keep the content structures much better while transferring the corresponding style effectively.

\subsection{Quantitative Evaluation}
\label{sec: Quantitative Evaluation}
In this section, we assess our model with some evaluation metrics. Specifically, we adopt deception rate~\cite{sanakoyeu2018style} to measure \textit{style accuracy}, and employ learned perceptual image patch similarity (LPIPS) distance~\cite{zhang2018unreasonable} to measure \textit{content distortion} and \textit{style diversity}. 

\subsubsection{Deception rate}
This metric was proposed in AST~\cite{sanakoyeu2018style} to measure the \textit{style accuracy} of stylized images. Specifically, a VGG-16 network was pre-trained to classify artists on 
WikiArt. The deception rate was calculated as the proportion of generated images where the network predicts the correct artist.

\subsubsection{LPIPS distance}
LPIPS distance~\cite{zhang2018unreasonable} measures the average feature distances between two images. We use this metric to compute \textit{content distortion} and \textit{style diversity}. Specifically, We refer to \textit{content distortion} as the LPIPS distance between the content image and their stylized results with the guidance of a reference image or a domain label. Smaller distance means less distortion. As for \textit{style diversity}, this metric does not apply for image-guided methods as they can only generate a deterministic stylized result with the input of a specific content image and style reference. 
For domain-guided methods, we compute \textit{style diversity} as the LPIPS distance between the diverse stylized results generated from the same content image and domain label. Larger distance implies higher diversity of stylization results.

\begin{table*}[!h]
\begin{center}
\caption{Quantitative comparisons between our method and baselines. We divide the methods into two groups: image-guided and domain-guided. Our method can work in both ways, where Ours-I and Ours-D mean taking a style image and domain label as reference respectively. Our method achieves highly competitive performance for all metrics in both the image-guided group and domain-guided group. }
\label{table:metric}
\begin{tabular}{|c|c|c|c|c|}
\hline
Method    & Style         & Content                  & Style  \\
          & Accuracy($\uparrow$)  & Distortion($\downarrow$) & Diversity($\uparrow$)\\
\hline
\hline
AdaIN~\cite{huang2017arbitrary}      & 0.291             & 0.577              & -\\ 
ArtFlow~\cite{an2021artflow}         & 0.272             & 0.576              & -\\ 
StyleID~\cite{chung2024style}        & 0.077             & 0.570              & -\\ 
AesFA~\cite{kwon2024aesfa}           & 0.194             & 0.581              & -\\ 
MambaST~\cite{botti2025mamba}        & 0.195             & \textbf{0.511}     & -\\
Ours-I                               & \textbf{0.414}    & 0.560     & -\\ 
\hline
\hline
AST~\cite{sanakoyeu2018style}        & 0.286             & 0.634              & 0\\ 
ASMA-GAN~\cite{chen2020anisotropic}  & 0.072             & 0.622              & 0\\ 
Ours-D                               & \textbf{0.361}    & \textbf{0.551}     & \textbf{0.295} \\ 
\hline

\end{tabular}
\end{center}
\end{table*}

We divide all the methods into two groups: image-guided methods (rows 1-6) and domain-guided methods (rows 7-9). For image-guided methods, we select 50 style images from 5 artists as style input. As for domain-guided methods, we sample 50 random noises together with 5 artists' names as style input. Then we select 100 content images as the content input and generate 5000 stylized results for each method. For fair comparison, all the input images are resized to 256$\times$256 resolutions in the inference stage. The results are reported in Tab.~\ref{table:metric}. As shown in the results, our approach exhibits substantial improvements over all baseline methods in each evaluated group. The only exception is observed in content distortion, where MambaST achieves competitive performance. However, MambaST demonstrates weaker style learning performance, achieving only a score of 0.19 for style accuracy.

Note that in each group, our method outperforms the other baselines by a large margin, except for the content distortion for the MambaST method, which shows the effectiveness and superiority of our framework.

\subsection{Ablation Study}
\label{sec: Ablation Study}
In this section, we evaluate the effectiveness of supervised contrastive loss in our method and validate its importance by an ablation study. We train an ablated version of our model that does not involve supervised contrastive loss ${L}_{sc}$. Then we conduct qualitative and quantitative comparisons between our model and its ablated version.

\begin{figure*}[!h]
\centering
\subfigure[]{\includegraphics[width=0.3\linewidth]{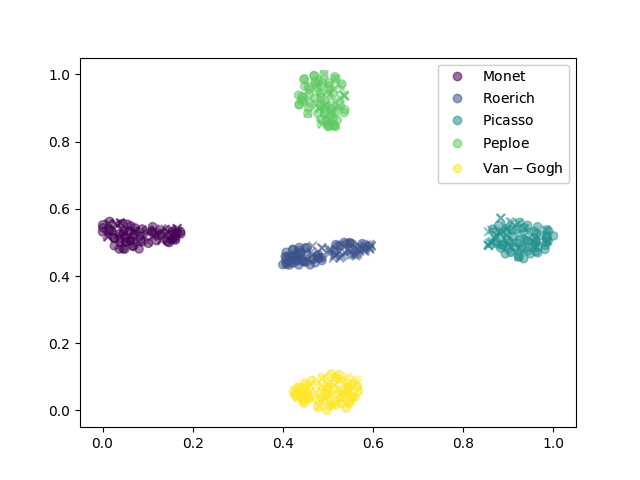}%
\label{base}}
\hfil
\subfigure[]{\includegraphics[width=0.3\linewidth]{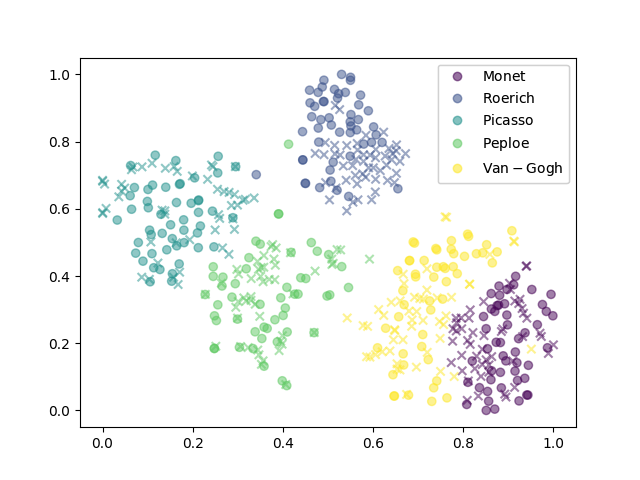}%
\label{ablation}}
\hfil
\subfigure[]{\includegraphics[width=0.3\linewidth]{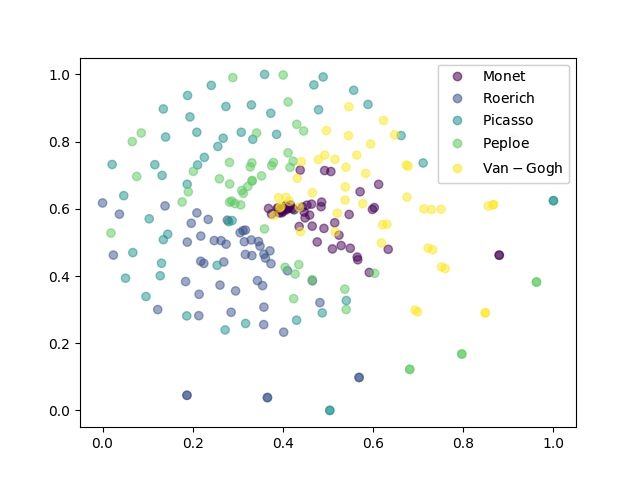}%
\label{vgg}}
\caption{T-SNE embedding visualization of style codes from different artist domains. The symbol ``$\circ$'' represents style codes generated from image-guided branch, while ``$\times$'' are style codes generated from domain-guided branch. (a) With Contrastive Loss. (b) Without Contrastive Loss. (c) VGG Space.}
\label{fig:tsne}
\end{figure*}

We visualize the style codes generated by the image-guided branch and domain-guided branch through t-SNE visualization. Specifically, for image-guided branch, we randomly select 50 artworks of each artist and feed them into style encoder $\mathbf{E}_s$ to get style codes. As for domain-guided branch, we sample 50 noises together with 5 domain labels and inject them to the denoising process of conditional DDPM module. 

As shown in Fig.~\ref{fig:tsne} (a), the style codes of each artist are clustered well with the proposed supervised contrastive loss. Moreover, it can be found that the style codes generated by the proposed conditonal DDPM module are aligned well with those extracted from reference style images, which indicates that the style of each artist is modeled properly. The clustering results without contrastive loss are shown in Fig.~\ref{fig:tsne} (b). The style codes of different artists can be clustered to some extent, but the boundaries of different artists are not clear. Specifically, the style codes of \textit{Van-Gogh} and \textit{Monet} are not distinguishable with each other. We further visualize the style features extracted from the pretrained VGG encoder, we can see that the style features of different artists are mixed together. This experiment validates that the style loss  helps improve the separability of style codes to a certain degree. While with supervised contrastive loss, we can get more distinctive style codes of different artists.

\begin{table}[!h]
\begin{center}
\caption{Quantitative comparisons between our method and its ablated version. Ours-I and Ours-D are the results of image-guided and domain-guided branches of our method. Ours-I-A and Ours-D-A are corresponding results using the ablated version (i.e., without supervised contrastive loss).}
\label{table:ablation}
\begin{tabular}{|c|c|c|c|c|}
\hline
Method    & Style         & Content                   & Style   \\
          & Accuracy($\uparrow$)  & Distortion($\downarrow$)  & Diversity($\uparrow$)\\
\hline
\hline
Ours-I    & \textbf{0.414}    & 0.560                 & - \\ 
Ours-I-A  & 0.374             & 0.560                 & - \\ 
\hline
\hline
Ours-D    & \textbf{0.361}    & \textbf{0.551}        & 0.295 \\ 
Ours-D-A  & 0.345             & 0.554                 & \textbf{0.329} \\ 
\hline

\end{tabular}
\end{center}
\end{table}

Then, we perform quantitative comparisons between our method and its ablated version. The results are reported in Tab.~\ref{table:ablation}. Note that \textit{Ours-I-A} and \textit{Ours-D-A} represent the ablated version of our image-guided branch and domain-guided branch, respectively. Although $\mathbf{L}_{sc}$ causes slight degradation in \textit{style diversity}, it is crucial to the improvement of \textit{style accuracy} for both of the branches. This experiment validates the effectiveness of $\mathbf{L}_{sc}$, and it is important for the style separation of different artists.

\section{Conclusions}
In this paper, we introduce a unified framework for diverse style transfer that simultaneously supports multiple artists. Our work successfully addresses two significant limitations in the current domain-guided style transfer paradigm: the lack of multi-domain generalization within a single model and the inability to capture the intrinsic diversity of an individual artist's style. The primary strength of our approach lies in its integrative design, which effectively bridges the gap between image-guided and domain-guided methods. By employing supervised contrastive learning, we have demonstrated a significant improvement in extracting discriminative and separable style representations for different artists within a unified latent space. This enhances the model's ability to accurately capture and distinguish distinct artistic genres. Furthermore, the integration of a conditional DDPM marks a pivotal advancement. It allows us to move beyond deterministic mappings and instead model the complex, multi-modal distribution of styles inherent to each artist. This architecture not only enables high-quality stylization from a single reference image but also empowers users to generate a rich variety of plausible stylizations using only an artist's name as a condition. Extensive qualitative and quantitative experiments validate the effectiveness and superiority of our approach. We believe our work offers valuable insights and tools for digital artists. our framework provides greater flexibility and creative control, allowing them to seamlessly switch between different artistic influences using a single, efficient model. However, the current model is trained and evaluated on images at a resolution of 256$\times$256.  Scaling to higher resolutions while maintaining the diversity and quality of stylization remains a technical challenge that needs to be addressed for broader practical application. We plan to solve it by hierarchical or multi-scale diffusion models tailored for the architecture in the future.

\section*{Acknowledgements}
Our work is partially funded by Natural Science Foundation of China (62362051, 62472205, 62172198), Natural Science Foundation of Jiangxi Province (20232BCJ22001, 20232BAB212013, 20232BAB202047, 20232BBE50022) and we also thank the Opening Project of Nanchang Innovation Institute, Peking University.






\bibliographystyle{elsarticle-num} 
\bibliography{cas-refs}



\end{document}